%% file: humanoid_paper.tex
\UseRawInputEncoding
\documentclass[letterpaper, 10 pt, journal, twoside]{IEEEtran} 

\title{CarryMPC: CBF-Based Nonlinear MPC for Cooperative Humanoid Loco-Manipulation}

\usepackage{amsmath,amssymb,amsfonts}
\usepackage{mathtools}
\usepackage{cite}
\usepackage{graphicx} 
\usepackage{epsfig} 
\usepackage{times} 
\usepackage{xcolor}
\usepackage{balance}
\usepackage{multicol}
\usepackage{array}
\usepackage{multirow}
\usepackage{booktabs}
\usepackage[colorlinks=true, allcolors=blue]{hyperref}

\newcommand{\Real}{\mathbb{R}}
\newcommand{\col}{\textrm{col}}
\newcommand{\Integer}{\mathbb{Z}_{\geq0}}
\newcommand{\Integerpos}{\mathbb{Z}_{>0}}
\newcommand{\diag}{\textrm{diag}}

\newcommand{\des}{\textrm{des}}

\newcommand{\terminal}{\textrm{terminal}}

\newcommand{\reff}{\mathrm{ref}}

\newcommand{\Graphnet}{\mathcal{G}}
\newcommand{\Vset}{\mathcal{V}}
\newcommand{\Aset}{\mathcal{A}}
\newcommand{\Eset}{\mathcal{E}}

\newcommand{\Uset}{\mathcal{U}}
\newcommand{\Oset}{\mathcal{O}}

\newcommand{\Cset}{\mathcal{C}}

\newcommand{\Load}{\textrm{L}}

\newcommand{\SO}{\textrm{SO}(3)}
\newcommand{\SEthree}{\textrm{SE}(3)}

\newcommand{\ve}{\textrm{vec}}
\newcommand{\tr}{\textrm{tr}}

\usepackage{etoolbox}
\usepackage{ragged2e}

\makeatletter
\patchcmd{\@makecaption}{\scshape}{}{}{}
\patchcmd{\@makecaption}{\\{\normalfont\footnotesize #2}}{\par\justifying\noindent{\normalfont\footnotesize #2}}{}{\PackageWarning{humanoid_paper}{Table caption alignment patch failed}}
\makeatother

\AtBeginEnvironment{equation*}{\vspace{-3pt}}
\AtEndEnvironment{equation*}{\vspace{-3pt}}
\AtBeginEnvironment{equation}{\vspace{-3pt}}
\AtEndEnvironment{equation}{\vspace{-3pt}}
\AtBeginEnvironment{align}{\vspace{-3pt}}
\AtEndEnvironment{align}{\vspace{-3pt}}
\AtBeginEnvironment{alignat}{\vspace{-3pt}}
\AtEndEnvironment{alignat}{\vspace{-3pt}}

\newtheorem{lemma}{\textbf{Lemma}}

\newtheorem{remark}{\textbf{Remark}}

\author{Ruturaj S. Sambhus$^{1}$, Dohyeon Kim$^{1}$, and Kaveh Akbari Hamed$^{1}$%
\thanks{$^{1}$R. S. Sambhus, D. Kim, and K. Akbari Hamed (Corresponding Author) are with the Department of Mechanical Engineering, Virginia Tech, Blacksburg, VA 24061, USA, {\tt\footnotesize \{ruturajsambhus, dohyeon, kavehakbarihamed\}@vt.edu}.}}

\begin{document}
\maketitle

\begin{abstract}
This paper presents CarryMPC, a nonlinear model predictive control (NMPC) framework based on control barrier functions (CBFs) for cooperative loco-manipulation by two humanoid robots carrying a shared payload with both hands. The robots and payload are modeled as a networked kinematic system with rigid grasp constraints, which the proposed discrete-time model preserves exactly. Using only a payload reference, a centralized NMPC coordinates the pelvis and hand motions of both robots, while CBFs promote obstacle avoidance for the payload, hands, and bases, as well as feasible arm postures. Local reinforcement learning-based whole-body controllers track the resulting commands. Experiments on two Unitree G1 humanoids demonstrate undisturbed payload tracking with mean horizontal errors below $2.5$~cm, recovery from strong pushes, and transportation over, under, and around obstacles without a path planner. The NMPC achieves a success rate of $75\%$ over $20$ random obstacle layouts in simulation, compared with $10\%$ for a one-step CBF-based quadratic program, with an $89\%$ reduction in average RMS payload position error. Simulation ablation studies show the role of the main CBF types and demonstrate robustness to unmodeled payloads of up to $8$~kg and command delays of up to $200$~ms. The formulation also extends to three humanoids in simulation.
\end{abstract}

\begin{IEEEkeywords}
Legged robots, Optimization and optimal control, Multi-robot systems
\end{IEEEkeywords}

\input{section_I_introduction}

\input{section_III_modeling}

\input{section_IV_cbf}

\input{section_V_nmpc}

\input{section_VI_wbc}

\input{section_VII_experiments}

\input{section_VIII_conclusion}

\bibliographystyle{IEEEtran}
\bibliography{references}
\end{document}

%% file: section_I_introduction.tex
\vspace{-0.5em}
\section{Introduction}
\label{sec:Intro}

\begin{figure*}[t]
\centering
\includegraphics[width=\textwidth]{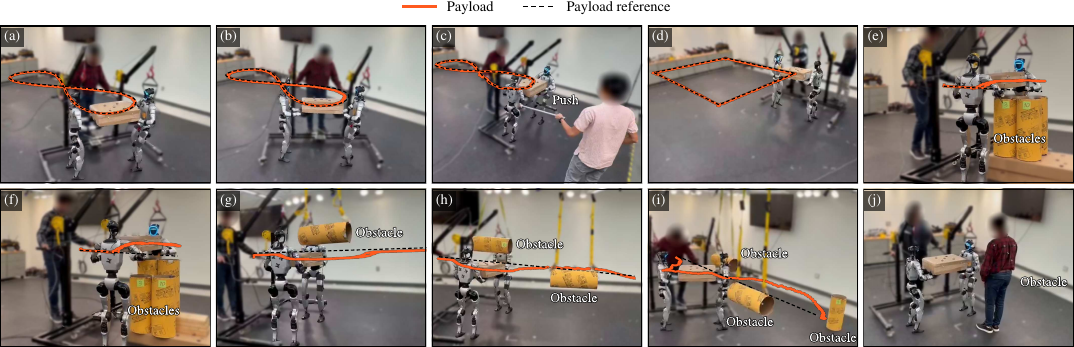}
\vspace{-1.8em}
\caption{Snapshots of the hardware experiments. Payload tracking: (a) level figure eight, (b) figure eight with banking, (c) figure eight under external pushes, and (d) rectangle. Obstacle avoidance: (e) over equal-height cylinders, (f) over uneven cylinders, (g) under one bar, (h) two bars, (i) three obstacles, and (j) a dynamic obstacle. The payload returns in (e)--(g), but only the forward reference is shown. In (h) and (i), the payload passes behind the front bar.}
\label{fig:snapshots}
\vspace{-1.2em}
\end{figure*}

Humanoid robots can walk and use both arms, which makes them well suited for carrying objects in spaces designed for people. When an object is too large or heavy for one robot, two humanoids can carry it together. This task is challenging because the grasps connect the robots through the payload, so a step or turn of one humanoid affects the arms of both. The robots must coordinate walking and hand motions, maintain their grasps, and respect their arm limits, while keeping the payload, hands, and bodies clear of obstacles. To address these challenges, this paper develops CarryMPC, a nonlinear model predictive control (NMPC) framework with control barrier functions (CBFs) that plans these motions jointly over a prediction horizon, while local whole-body controllers (WBCs) based on reinforcement learning (RL) maintain balance and track the plan.

\vspace{-0.5em}
\subsection{Related Work}
\label{sec:Related_Work}

\textit{Predictive and Safe Control of Legged Robots:} Most model predictive control (MPC) methods for legged robots plan with simplified models, such as centroidal dynamics~\cite{orin2013centroidal} and single rigid bodies~\cite{Kim_Wensing_Convex_MPC_01,Wensing_VBL_HJB,Abhishek_Hae-Won_TRO,Leila_Hamed_RAL,Ruturaj_Locomanipulation_RAL}, while others use the full-order dynamics~\cite{Patrick_TRO_Review,crocoddyl,ProxDDP_TRO}. For humanoids, MPC has also been used to manipulate heavy objects with a single robot~\cite{Li_Nguyen_ACC2023}. CBFs~\cite{Ames_CBF} provide a systematic way to add safety constraints to such controllers. They have been used for collision avoidance in multi-robot systems~\cite{CBF_MRS} and legged locomotion~\cite{NMPC_CBF_Sreenath,NMPC_CBF_Ames_Hutter,Basit_RAL}, and for self-collision avoidance of humanoids~\cite{Khazoom_CBF_Humanoids}. These works consider robots that do not share a payload.

\textit{Cooperative Transportation:} Optimization-based planners have been developed for teams of wheeled robots and mobile manipulators that carry an object together~\cite{Alonso_multi_robot_IJRR,Kennel_payload_trajectory_opt_RAL}. For quadrupeds, layered controllers coordinate robots that are rigidly connected to each other~\cite{Jeeseop_TRO}, and a CBF-based quadratic program (QP) has been used to correct their reference commands at each time step~\cite{JKim_CBF_CooperativeLoco}. MPC has further been applied to quadruped teams that move a shared object, in centralized~\cite{DeVincenti2023CLM,Ruturaj_Hamed_2026SafetyCriticalCentralizedNMPC}, distributed~\cite{Zhou2026ACLM,Sambhus_ADMM_RAL}, and hierarchical~\cite{Sombolestan_CLM_2024} forms, with CBFs for obstacle avoidance in~\cite{Ruturaj_Hamed_2026SafetyCriticalCentralizedNMPC,Zhou2026ACLM,Sambhus_ADMM_RAL,Sombolestan_CLM_2024}. However, the quadrupeds in these CBF-based works push the payload, carry it through a fixed attachment on the body, or hold it with a single arm. Humanoids instead hold it with both hands, so the hand motions and arm postures must also be planned and constrained. For two humanoids, a centralized convex MPC was developed in~\cite{Hawley_RAS2019} to maintain balance, with separate modules for arm compliance and footstep planning. In contrast, CarryMPC jointly optimizes the pelvis and hand motions of both humanoids via NMPC and imposes the CBFs within the same problem.

\textit{Learning-Based Collaboration:} RL has enabled quadruped teams to push, lift, and carry objects~\cite{2509.14342,2411.07104,2603.23278,2509.13239}. Very recently, learned policies have also allowed humanoid teams to carry objects through confined spaces~\cite{PIVOT2026}, navigate buildings with onboard perception~\cite{EgoCo2026}, and collaborate in larger teams without network communication~\cite{HeaveHo2026}, and a benchmark for humanoid collaboration has been introduced~\cite{CoMicBench2026}. These methods coordinate the team mainly through learned policies and do not explicitly impose grasp and obstacle-avoidance constraints in an online optimization. In contrast, we use RL only for the whole-body control of each humanoid and coordinate the team with a centralized NMPC, in which rigid grasps are equality constraints and CBFs are imposed over the prediction horizon.

\vspace{-0.5em}
\subsection{Contributions}
\label{sec:Contributions}

The main \textit{contributions} of this work are threefold. First, a networked kinematic model is developed for two humanoids that hold a rigid payload with both hands. A grasp-preserving correction ensures that the discrete-time model satisfies the rigid grasp constraints exactly.

Second, a centralized CBF-based NMPC is developed that plans the pelvis and hand motions of both humanoids from a payload reference alone. Six types of CBFs address obstacle avoidance for the payload, hands, and bases, as well as arm posture limits. RL-based WBCs track the resulting commands.

Third, CarryMPC is validated in hardware experiments on two Unitree G1 humanoids, including payload tracking, external pushes, and static and dynamic obstacles (Fig.~\ref{fig:snapshots}). In simulation, it achieves a $75\%$ success rate over $20$ random obstacle layouts, compared with $10\%$ for a one-step CBF-QP, and reduces the average RMS payload position error by $89\%$. Simulation ablation studies evaluate the main CBF types, unmodeled payload mass, and command delays, and the formulation is extended to three humanoids.

%% file: section_III_modeling.tex
\vspace{-0.5em}
\section{Networked Model of Cooperative Loco-Manipulation}
\label{sec:Networked_Model}

We develop a networked kinematic model of two humanoids carrying a rigid payload (Fig.~\ref{fig:overview}(b)), with bimanual coupling, collision avoidance, and manipulation feasibility constraints for predictive control. Let $I_n$ and $0_{m\times n}$ denote the identity and zero matrices, and $\SO$ and $\SEthree$ the special orthogonal and Euclidean groups, respectively. Let $\tr(\cdot)$, $\ve(\cdot)$, and $\col(\cdot)$ denote the trace, vectorization, and column stacking operators, respectively.

\vspace{-0.5em}
\subsection{Network Structure}
\label{sec:Network_Structure}

Two Unitree G1 humanoids, indexed by $\Aset:=\{1,2\}$, and the payload node $\Load$ form an undirected star graph $\Graphnet(\Vset,\Eset)$, with vertex set $\Vset:=\Aset\cup\{\Load\}$ and edge set $\Eset:=\{\{i,\Load\}:i\in\Aset\}$. Each edge represents two rigid hand attachments; collision avoidance further couples the agents. Superscripts $i$, $\Load$, and $i\Load$ identify the agent, payload, and their interconnection, respectively, and the subscript $s\in\mathcal H:=\{l,r\}$ identifies the left or right hand. The model assumes level ground, constant pelvis height, zero pelvis roll and pitch, and ideal tracking by the WBCs, which also handle the waist motion.

\vspace{-0.5em}
\subsection{Local Kinematics and Coupling Constraints}
\label{sec:Local_Dynamics}

\begin{figure*}[t]
\centering
\includegraphics[width=\textwidth]{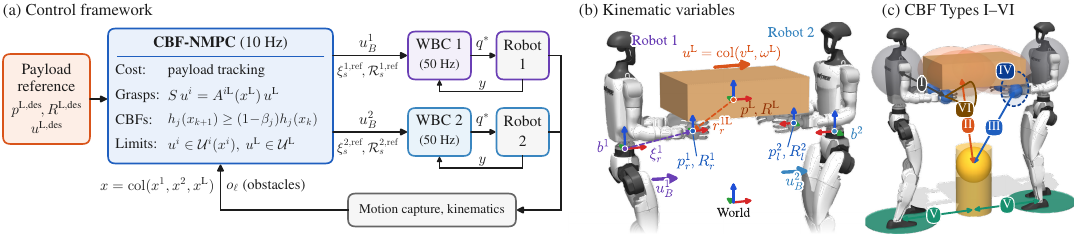}
\vspace{-2.0em}
\caption{Overview of the proposed CarryMPC framework. (a) The centralized CBF-NMPC sends pelvis velocity and hand pose references to the local RL-based WBCs, for $s\in\{l,r\}$. (b) Main variables of the networked model, shown for one hand of each robot. Thick arrows denote inputs. (c) CBFs for hand--torso (I), payload--obstacle (II), and hand--obstacle (III) clearance, hand workspace (IV), base clearance (V), and hand orientation (VI).}
\label{fig:overview}
\vspace{-1.1em}
\end{figure*}

\textit{Local Kinematics:} For agent $i\in\Aset$, define the planar pelvis configuration $b^i:=\col(b_x^i,b_y^i,\psi^i)\in\Real^{3}$, with yaw $\psi^i$ (Fig.~\ref{fig:overview}(b)). Its world-frame pose is
\begin{equation}
 p_B^i:=\col(b_x^i,b_y^i,b_z^i)\in\Real^{3}, \quad R_B^i:=R_z(\psi^i)\in\SO,
\end{equation}
where $b_z^i$ is the constant pelvis height and $R_z(\cdot)$ denotes rotation about the $z$-axis. With world-frame hand poses $(p_s^i,R_s^i)\in \SEthree$, $s\in\mathcal H$, define the \textit{local state} and \textit{input} as
\begin{equation}\label{eq:local_state_input}
 \begin{aligned}
x^i&:=\col\big(b^i,p_l^i,\ve(R_l^i),p_r^i,\ve(R_r^i)\big)\in\Real^{27},\\
 u^i&:=\col(u_B^i,u_l^i,u_r^i)\in\Real^{15}.
 \end{aligned}
\end{equation}
The \textit{pelvis input} $u_B^i:=\col(v_x^i,v_y^i,\omega_B^i)\in\Real^3$ comprises the body-frame planar pelvis velocity and yaw rate, and the \textit{hand input} $u_s^i:=\col(v_s^i,\omega_s^i)\in\Real^6$ denotes the geometric twist of hand $s$, with linear velocity of the hand-frame origin and angular velocity both expressed in the world frame. The kinematics are
\begin{equation}\label{eq:local_kinematics}
 \dot b^i=R_B^i\,u_B^i,\quad
 \dot p_s^i=v_s^i,\quad \dot R_s^i=\widehat{\omega_s^i}\,R_s^i,
\end{equation}
where $\widehat a\,b:=a\times b$ for $a,b\in\Real^3$.

\textit{Payload Kinematics:} With payload pose $(p^\Load,R^\Load)\in\SEthree$, whose origin is the nominal center of the four palms, define the \textit{payload state} $x^\Load:=\col(p^\Load,\ve(R^\Load))\in\Real^{12}$ and \textit{virtual input} $u^\Load:=\col(v^\Load,\omega^\Load)\in\Real^6$, the geometric twist of the payload expressed in the world frame. The payload kinematics are
\begin{equation}\label{eq:payload_kinematics}
 \dot p^\Load=v^\Load,\qquad
 \dot R^\Load=\widehat{\omega^\Load}\,R^\Load.
\end{equation}
The agents realize the common motion specified by $u^\Load$, which is not an actuator input (Fig.~\ref{fig:overview}(b)).

\textit{Coupling:} Let $r_s^{i\Load}\in\Real^3$ and $Q_s^{i\Load}\in\SO$ denote the constant local position and orientation of hand $s$ of agent $i$ in the payload frame. Rigid grasps impose holonomic constraints
\begin{equation}\label{eq:holonomic_constraints}
 p_s^i=p^\Load+R^\Load\,r_s^{i\Load},\quad
 R_s^i=R^\Load\,Q_s^{i\Load},\quad s\in\mathcal H.
\end{equation}
Differentiating \eqref{eq:holonomic_constraints} via \eqref{eq:local_kinematics}, \eqref{eq:payload_kinematics} yields the \textit{velocity constraints} 
\begin{equation}\label{eq:hand_velocity_constraints}
 u_s^i=A_s^{i\Load}(x^\Load)\,u^\Load,\;\;
 A_s^{i\Load}(x^\Load):=
 \begin{bmatrix} I_3&-\widehat{R^\Load\,r_s^{i\Load}}\\0_{3\times3}&I_3\end{bmatrix}.
\end{equation}
With $S:=[0_{12\times3}\ I_{12}]$ and $A^{i\Load}:=\col(A_l^{i\Load},A_r^{i\Load})\in\Real^{12\times6}$,
\begin{equation}\label{eq:velocity_level_constraints}
 S\,u^i-A^{i\Load}(x^\Load)\,u^\Load=0,\qquad i\in\Aset.
\end{equation}
These velocity constraints ensure that the motion of all four hands is consistent with the rigid-body motion of the shared payload.

\textit{Pelvis-Relative Hand Commands:} While the networked model describes hand motion in the world frame, the local WBC receives hand pose references relative to the pelvis. Accordingly, the relative hand position and orientation are
\begin{equation}\label{eq:relative_pose}
 \xi_s^i:=(R_B^i)^\top\,(p_s^i-p_B^i),\quad
 \mathcal R_s^i:=(R_B^i)^\top\,R_s^i.
\end{equation}
Let $\Uset^i(x^i)\subseteq\Real^{15}$ denote the state-dependent admissible input set, defined by box constraints on the pelvis inputs and on the linear and angular velocities of each hand relative to the moving pelvis, obtained by differentiating \eqref{eq:relative_pose} along \eqref{eq:local_kinematics}. Similarly, let $\Uset^\Load\subseteq\Real^6$ denote the admissible virtual payload input set defined by box constraints on the payload linear and angular velocities. 

\vspace{-0.5em}
\subsection{Constraint-Consistent Discrete-Time Model}
\label{sec:Discrete_Model}

Let $t\in\Integer:=\{0,1,\cdots\}$ be the discrete-time index and $T>0$ the sampling period. Omitted time arguments denote $t$ and superscript $+$ denotes $t+1$. We use forward Euler integration for the pelvis configuration and payload position, and the matrix exponential, evaluated via Rodrigues' formula, for rotations to preserve $\SO$. From \eqref{eq:local_kinematics} and \eqref{eq:payload_kinematics}, the pelvis and payload updates are
\begin{equation}\label{eq:base_payload_discrete}
 \begin{aligned}
 (b^i)^+&=b^i+T\, R_B^i\,u_B^i,\quad
 (p^\Load)^+=p^\Load+T\, v^\Load,\\
 (R^\Load)^+&=E^\Load\,R^\Load,\quad
 E^\Load:=\exp(T\,\widehat{\omega^\Load}).
 \end{aligned}
\end{equation}
The payload updates are exact for constant world-frame linear and angular velocities over each sampling interval. Forward Euler integration of the hand position, $p_s^i+T\, v_s^i$, generally violates the rigid grasp constraints during payload rotation. We therefore add a grasp-preserving correction, yielding the hand updates
\begin{equation}\label{eq:hand_discrete}
 \begin{aligned}
 (p_s^i)^+&=p_s^i+T\, v_s^i+\underbrace{\big(E^\Load-I_3-T\,\widehat{\omega^\Load}\big)\,R^\Load\,r_s^{i\Load}}_{\text{grasp-preserving correction}},\\
 (R_s^i)^+&=\exp(T\,\widehat{\omega_s^i})\,R_s^i.
 \end{aligned}
\end{equation}
The correction restores the higher-order rotation terms neglected by forward Euler, so that the hands remain rigidly attached to the payload, as shown in Lemma~\ref{lem:grasp_consistency}.

Collecting \eqref{eq:base_payload_discrete} and \eqref{eq:hand_discrete} gives the agent and payload models
\begin{equation}\label{eq:network_discrete}
 \begin{aligned}
 x^i(t+1)&=f^i\big(x^i(t),u^i(t),x^\Load(t),u^\Load(t)\big),\\
 x^\Load(t+1)&=f^\Load\big(x^\Load(t),u^\Load(t)\big),
 \end{aligned}
\end{equation}
where $f^i$ depends on $x^\Load$ and $u^\Load$ through the correction in \eqref{eq:hand_discrete}.

\begin{lemma}[Preservation of Rigid Grasp Constraints]\label{lem:grasp_consistency}
Suppose that the initial configuration satisfies \eqref{eq:holonomic_constraints}. If the velocity constraints \eqref{eq:velocity_level_constraints} hold at every sampling instant, the discrete-time model \eqref{eq:network_discrete} preserves the holonomic constraints at all subsequent sampling instants.
\end{lemma}

\begin{IEEEproof}
Assume \eqref{eq:holonomic_constraints} holds at $t$. Under \eqref{eq:velocity_level_constraints}, \eqref{eq:hand_velocity_constraints} gives $v_s^i=v^\Load+\widehat{\omega^\Load}\,R^\Load\,r_s^{i\Load}$ and $\omega_s^i=\omega^\Load$. Substituting these and \eqref{eq:holonomic_constraints} into \eqref{eq:hand_discrete} yields $(p_s^i)^+=p^\Load+T\,v^\Load+E^\Load R^\Load\,r_s^{i\Load}=(p^\Load)^++(R^\Load)^+\,r_s^{i\Load}$ and $(R_s^i)^+=E^\Load\,R^\Load\,Q_s^{i\Load}=(R^\Load)^+\,Q_s^{i\Load}$. Thus, \eqref{eq:holonomic_constraints} holds at $t+1$, and the claim follows by induction.
\end{IEEEproof}


%% file: section_IV_cbf.tex
\vspace{-0.5em}
\section{Collision Avoidance and Feasibility CBFs}
\label{sec:Safety_Constraints}

We define six CBF classes for collision avoidance and workspace feasibility (Fig.~\ref{fig:overview}(c)), using spherical envelopes for hands and torso, ellipsoidal envelopes for the payload, vertical cylinders for bases, and a bound on pelvis-relative hand orientations. Let $\Oset:=\{1,\ldots,n_{\Oset}\}$ index obstacle spheres with centers $o_\ell\in\Real^3$ and radii $\rho_\ell>0$; bars are covered by multiple spheres, and each vertical cylinder is represented by one sphere at its top. The centers are updated at each sampling instant and held constant over the prediction horizon. Let $\delta\geq0$ denote the clearance margin.

\textit{Types I and III (Hand--Torso and Hand--Obstacle):} These CBFs maintain clearance between each hand and its torso, with radii $\rho_H,\rho_T$ and torso center $c_T^i:=p_B^i+R_B^i\,a_T$, where $a_T\in\Real^3$ is a fixed pelvis-frame offset, and between each hand and obstacle (Fig.~\ref{fig:overview}(c)):
\begin{equation}\label{eq:cbf_I}
 \begin{aligned}
 h_{\mathrm I}^{i,s}(x^i)&:=\|p_s^i-c_T^i\|^2-(\rho_H+\rho_T+\delta)^2,\\
 h_{\mathrm{III}}^{i,s,\ell}(x^i)&:=\|p_s^i-o_\ell\|^2-(\rho_H+\rho_\ell+\delta)^2.
 \end{aligned}
\end{equation}

\textit{Type II (Payload--Obstacle):} This CBF keeps the payload clear of obstacles by covering it with $M$ ellipsoids of payload-frame centers $a_m$ and horizontal and vertical semi-axes $\rho_m$ and $\rho_z\leq\rho_m$, for $m\in\{1,\ldots,M\}$ and $\ell\in\Oset$:
\begin{equation}\label{eq:cbf_II}
 h_{\mathrm{II}}^{m,\ell}(x^\Load):=\|\Lambda_\ell\,(p^\Load+R^\Load\,a_m-o_\ell)\|^2-(\rho_m+\rho_\ell+\delta)^2,
\end{equation}
where $\Lambda_\ell:=\diag\big(1,1,\frac{\rho_m+\rho_\ell+\delta}{\rho_z+\rho_\ell+\delta}\big)$ reduces the vertical clearance required for a flat payload (Fig.~\ref{fig:overview}(c)).

\textit{Type IV (Hand Workspace):} This CBF confines each hand to a pelvis-relative ellipsoidal workspace centered at $\bar\xi_s^i$ with symmetric positive-definite shape matrix $P_s^i\in\Real^{3\times3}$:
\begin{equation}\label{eq:cbf_IV}
 h_{\mathrm{IV}}^{i,s}(x^i):=1-(\xi_s^i-\bar\xi_s^i)^\top\,P_s^i\,(\xi_s^i-\bar\xi_s^i).
\end{equation}

\textit{Type V (Base--Obstacle and Base--Base):} These CBFs maintain planar base--obstacle and inter-base clearances, with planar base position $\eta^i:=\Pi\,b^i$, projection matrix $\Pi:=[I_2\ 0_{2\times1}]$, and base radius $\rho_B$:
\begin{equation}\label{eq:cbf_V}
 \begin{aligned}
 h_{\mathrm{V}}^{i,\ell}(x^i)&:=\|\eta^i-\Pi\,o_\ell\|^2
 -(\rho_B+\rho_\ell+\delta)^2,\\
 h_{\mathrm V}^{1,2}(x^1,x^2)&:=\|\eta^1-\eta^2\|^2
 -(2\rho_B+\delta)^2.
 \end{aligned}
\end{equation}

\textit{Type VI (Hand Orientation):} This CBF keeps each pelvis-relative hand orientation $\mathcal R_s^i$ in \eqref{eq:relative_pose} within an angle $\theta_{\max}\in(0,\pi)$ of a preferred carrying orientation $\bar{\mathcal R}_s^i$, using $\tr(R)=1+2\cos\theta$ for a rotation by $\theta$:
\begin{equation}\label{eq:cbf_VI}
 h_{\mathrm{VI}}^{i,s}(x^i):=\tr\big((\bar{\mathcal R}_s^i)^\top\,\mathcal R_s^i\big)-1-2\cos\theta_{\max}.
\end{equation}
It prevents large wrist twists, outside the WBC training range and near the joint limits, when a humanoid turns relative to the payload.

\begin{remark}[Number of CBFs]
Types I--VI comprise $4$, $Mn_{\Oset}$, $4n_{\Oset}$, $4$, $2n_{\Oset}+1$, and $4$ CBFs, respectively, resulting in a total of $n_h:=13+(M+6)\,n_{\Oset}$ CBFs. Only the base--base CBF directly couples the agents.
\end{remark}

\textit{Discrete-Time CBF Constraints:} Let $x:=\col(x^1,x^2,x^\Load)\in\Real^{66}$ denote the \textit{global state} and index the safety functions in \eqref{eq:cbf_I}--\eqref{eq:cbf_VI} by $j\in\{1,\ldots,n_h\}$. Define the \textit{safe set} as $\Cset:=\{x:h_j(x)\geq0,\ \forall j\}$. Following~\cite{Ames_CBF,CBFNMPC_Koushil}, we impose
\begin{equation}\label{eq:discrete_cbf}
 h_j(x(t+1))-(1-\beta_j)\,h_j(x(t))\geq0,
\end{equation}
where $\beta_j\in(0,1]$ is the discrete-time CBF parameter. If $x(0)\in\Cset$ and \eqref{eq:discrete_cbf} holds at every step, then $h_j(x(t))\geq(1-\beta_j)^t\, h_j(x(0))\geq0$ for $t\geq1$. This establishes forward invariance of $\Cset$ at the prediction nodes for stationary obstacles, under ideal tracking and exact constraint satisfaction.


%% file: section_V_nmpc.tex
\vspace{-0.5em}
\section{CBF-Based Nonlinear Model Predictive Control}
\label{sec:NMPC}

We develop an NMPC (Fig.~\ref{fig:overview}(a)) that tracks a desired payload trajectory under the constraints of Sections~\ref{sec:Networked_Model} and \ref{sec:Safety_Constraints}.

\vspace{-0.5em}
\subsection{Objective Function}
\label{sec:NMPC_Cost}

Let $(p^{\Load,\des},R^{\Load,\des})$ and $u^{\Load,\des}$ denote the desired payload pose and twist, respectively. For $R_d,R\in\SO$, define the orientation error as $\epsilon(R_d,R):=\frac{1}{2}(R_d^\top\,R-R^\top\,R_d)^\vee\in\Real^{3}$, where $(\cdot)^\vee$ is the inverse of the hat map. This smooth error is a first-order approximation of the rotation logarithm near $R_d=R$. For the payload, we use the position error and a scalar trace-based orientation error,
\begin{equation}\label{eq:payload_tracking_error}
 e_p^\Load:=p^\Load-p^{\Load,\des},\quad
 e_R^\Load:=3-\tr\big((R^{\Load,\des})^\top R^\Load\big).
\end{equation}
With $\theta$ the rotation angle of $(R^{\Load,\des})^\top R^\Load$, $e_R^\Load=2(1-\cos\theta)$ increases monotonically up to $\theta=\pi$, whereas $\|\epsilon(R^{\Load,\des},R^\Load)\|^2=\sin^2\theta$ vanishes for a payload rotated by $180^\circ$.
To encourage comfortable carrying postures, let $\bar\xi_s^i$ and $\bar{\mathcal R}_s^i$ denote the preferred hand position and orientation relative to the pelvis. Using the relative poses in \eqref{eq:relative_pose}, define
\begin{equation}\label{eq:manipulation_error}
 \begin{aligned}
 e_s^i&:=\col\big(\xi_s^i-\bar\xi_s^i,
 \epsilon(\bar{\mathcal R}_s^i,\mathcal R_s^i)\big)\in\Real^6,\\
 e^i&:=\col(e_l^i,e_r^i)\in\Real^{12}.
 \end{aligned}
\end{equation}

\begin{remark}[Reference Trajectory]
Only the payload has a time-varying reference; the pelvis motions result from the manipulation errors and CBF constraints.
\end{remark}

Define the \textit{global input} as $u:=\col(u^1,u^2,u^\Load)\in\Real^{36}$ and let $\|a\|_W^2:=a^\top\,W\,a$. The state and input parts of the stage cost are
\begin{equation}\label{eq:nmpc_cost_terms}
 \begin{aligned}
 \mathcal{L}_x&:=\|e_p^\Load\|_{Q_p^\Load}^2+q_R^\Load\,e_R^\Load+
 \textstyle\sum_{i\in\Aset}\|e^i\|_{Q^i}^2,\\
 \mathcal{L}_u&:=\|u^\Load-u^{\Load,\des}\|_{W^\Load}^2+
 \textstyle\sum_{i\in\Aset}\|u^i\|_{W^i}^2.
 \end{aligned}
\end{equation}
Here, $Q_p^\Load\in\Real^{3\times3}$ and $Q^i\in\Real^{12\times12}$ are positive semidefinite, $q_R^\Load\geq0$, while $W^\Load\in\Real^{6\times6}$ and $W^i\in\Real^{15\times15}$ are positive definite. To promote smooth motion, we additionally penalize changes in $u$ using $W_{\Delta u}\in\Real^{36\times36}$ with $W_{\Delta u}\succeq0$.

\vspace{-0.5em}
\subsection{Finite-Horizon Optimal Control Problem}
\label{sec:NMPC_Problem}

Let $N\in\Integerpos$ denote the prediction horizon and $x_{k|t}$ and $u_{k|t}$ the state and input predicted at time $t$ for time $t+k$. Omitting $|t$ for compactness, the decision variables are the global state and input trajectories $\mathbf{x}:=\col(x_0,\ldots,x_N)\in\Real^{66(N+1)}$ and $\mathbf{u}:=\col(u_0,\ldots,u_{N-1})\in\Real^{36N}$. We define $\Delta u_k:=u_k-u_{k-1}$, where $u_{-1}$ is the previous input, including the virtual payload input. The centralized NMPC is given by
\begin{equation}\label{eq:nmpc_problem}
\begin{alignedat}{2}
 \min_{\mathbf{x},\mathbf{u}}\;&
 \mathrlap{\mathcal{L}_{\terminal}(x_N)+T\, \textstyle\sum_{k=0}^{N-1}\!
 \big[\mathcal{L}_{x,k}+\mathcal{L}_{u,k}+\|\Delta u_k\|_{W_{\Delta u}}^2\big]} &&\\
 \text{s.t.}\;&x_0=x(t),
 &&\;\text{\footnotesize(Initial condition)}\\
 &x^i_{k+1}=f^i(x^i_k,u^i_k,x^\Load_k,u^\Load_k),
 &&\;\text{\footnotesize(Local model)}\\
 &x^\Load_{k+1}=f^\Load(x^\Load_k,u^\Load_k),
 &&\;\text{\footnotesize(Payload model)}\\
 &S\,u^i_k=A^{i\Load}(x^\Load_k)\,u^\Load_k,
 &&\;\text{\footnotesize(Coupling)}\\
 &u^i_k\in\Uset^i(x^i_k),\quad u^\Load_k\in\Uset^\Load,
 &&\;\text{\footnotesize(Feasibility)}\\
 &h_j(x_{k+1})\geq(1-\beta_j)\,h_j(x_k),
 &&\;\text{\footnotesize(CBF constraint)}
\end{alignedat}
\end{equation}
where the stage constraints hold for $k=0,\ldots,N-1$, $i\in\Aset$, and $j=1,\ldots,n_h$, as applicable. The stage costs in \eqref{eq:nmpc_cost_terms} use the predicted states, inputs, and reference values at $t+k$. The terminal cost is $\mathcal{L}_{\terminal}(x_N):=\alpha_{\terminal}\, \mathcal{L}_{x,N}$, ${\alpha_{\terminal}>0}$.

\begin{remark}[Grasp Positions]
The grasp positions $r_s^{i\Load}$ are measured once before each experiment, using forward kinematics and motion capture, and then held constant. At each sampling instant, the hand states are reconstructed from the measured payload pose via \eqref{eq:holonomic_constraints}, so the initial condition satisfies the rigid grasp constraints.
\end{remark}

\vspace{-0.5em}
\subsection{Receding-Horizon Implementation}
\label{sec:NMPC_Implementation}

Problem~\eqref{eq:nmpc_problem} is transcribed via multiple shooting and warm-started with the previous solution. To bound the computation time, a fixed number of solver iterations is used; superscript $\star$ denotes the resulting, possibly suboptimal, solution. The pelvis velocity components of $u^{i,\star}_{0|t}$ command the local WBCs, while $x^{i,\star}_{1|t}$ specifies the next hand pose references relative to the predicted pelvis via \eqref{eq:relative_pose}. If the solver fails or independent monitors detect invalid measurements, grasp errors, or abrupt commands, the robots stop walking and hold their hand poses.


%% file: section_VI_wbc.tex
\vspace{-0.5em}
\section{RL-Based Whole-Body Control}
\label{sec:RL_WBC}

This section briefly presents the RL-based WBC of each humanoid. We omit the agent index $i$.

\vspace{-0.5em}
\subsection{Policy and Reward Design}

The policy receives the pelvis input $u_B$ and hand pose references $(\xi_s^\reff,\mathcal R_s^\reff)$. Hand positions are expressed in floor-relative coordinates as $\xi_s^\reff+b_z\,e_z$ in the pelvis-yaw frame, where $b_z$ is the constant nominal pelvis height and $e_z:=\col(0,0,1)$. The policy targets $(\xi_s^\ast,\mathcal R_s^\ast)$ approach these references subject to linear and angular velocity limits.

The policy maps observations $y\in\Real^{134}$ to actions $a\in\Real^{27}$, one per controlled joint, and joint position targets via
\begin{equation}
 a=\pi_\vartheta(y),\qquad q^\ast=\bar q+K_a\,a,
\end{equation}
where $\vartheta$ denotes the trained parameters, $\bar q$ the nominal joint configuration, and $K_a$ the diagonal action scaling matrix. Joint-level proportional-derivative (PD) controllers track $q^\ast$.

The actor observes inertial measurement unit (IMU) angular velocity and gravity direction, joint positions $q$ and velocities $\dot q$, previous actions, commands, a gait clock with period $0.6$~s, and hand errors $\tilde\xi_s:=\xi_s^\ast-\xi_s$ and $\tilde{\mathcal R}_s:=\mathcal R_s^\top\mathcal R_s^\ast$. The hand poses are computed from joint encoders and the IMU, without motion capture. The actor also observes $\tanh(100\,\tilde\xi_s)$ to emphasize small errors. The critic additionally observes pelvis velocity, foot contact states and forces, and noise-free hand errors during training. The actor and critic use multilayer perceptrons (MLPs) with three hidden layers of 512, 256, and 128 neurons and exponential linear unit (ELU) activations.

We extend the open-source Unitree walking policy~\cite{unitree_rl_mjlab} with hand tracking, adapting the rewards, floor-relative frame, and curriculum of~\cite{Seo_ResGAC_2026}. Unlike~\cite{Seo_ResGAC_2026}, no model-based arm controller is used. The reward $r:=\sum_{j=1}^{n_r}w_jr_j$ combines $n_r$ terms with weights $w_j$. Table~\ref{tab:rewards} provides the reward expressions and numerical weights. We add medium and broad hand-position kernels to the narrow one to provide useful gradients for large errors, and larger penalties on arm action rates and joint accelerations for smoother arm motion.

\vspace{-0.5em}
\subsection{Training and Deployment}
\label{sec:RL_Training}

We train the policy with proximal policy optimization (PPO)~\cite{PPO_Schulman2017} in $4{,}096$ parallel environments in MuJoCo~\cite{MuJoCo} using mjlab~\cite{Zakka_mjlab2026}. A five-stage curriculum progresses from stationary reaching to slow and then full-speed walking with $v_x\in[-0.5,0.8]$~m/s, $|v_y|\leq0.4$~m/s, and $|\omega_B|\leq0.8$~rad/s. Meanwhile, the main hand kernels in Table~\ref{tab:rewards} tighten from $\nu=0.02$ to $0.001$ for position and from $0.2$ to $0.02$ for orientation, with $\mu=0.01$ in the last stage and $\mu=\infty$ before. Hand goals are sampled from a library of $2\times10^5$ reachable, collision-free pairs generated by forward kinematics of random arm configurations. For robustness, we randomize friction ($0.3$--$1.6$), torso center of mass ($\pm5$~cm), and encoder offsets ($\pm0.015$~rad), apply pushes of up to $0.5$~m/s every $5$--$6$~s, and add observation noise. Training comprises $30{,}000$ iterations, with the policy running at $50$~Hz and the physics simulation at $200$~Hz, and takes approximately $13$~h on an NVIDIA RTX~3080~Ti. The policy is validated in MuJoCo via the hardware communication interface and deployed in C++ at the same policy frequency for each humanoid.

\begin{table}[t]
\centering
\caption{Reward terms. Superscript $\mathrm m$ denotes measured pelvis-frame velocities, with errors $\tilde v:=\col(v_x,v_y)-\Pi v_B^{\mathrm m}$ and $\tilde\omega:=\omega_B-e_z^\top\omega_B^{\mathrm m}$, where $\Pi$ is defined in \eqref{eq:cbf_V}, and $d_s:=3-\tr(\mathcal R_s^{\ast\top}\mathcal R_s)$. $R_P$ is the pelvis orientation, $\Sigma$ the diagonal posture tolerance (arms: $0.5$, wrists: $1.0$), $n$ the number of joints in each group, $\omega_T$ the torso angular velocity, $k_G$ the centroidal angular momentum, and $\Delta a$ the change in action between policy steps. Foot $f$ has height $z_f$, velocity $v_f$, and binary actual and planned contacts $c_f,s_f$. Foot terms apply during walking and stand still during standing. Two weights correspond to the two listed terms, in order. $^\dagger$Weight increased gradually during training~\cite{Holosoma}.}
\vspace{-0.5em}
\label{tab:rewards}
\footnotesize
\setlength{\tabcolsep}{2.5pt}
\begin{tabular}{@{}lll@{}}
\toprule
Term & Expression & Weight \\
\midrule
Linear velocity & $\exp\!\big(-(\|\tilde v\|^2+2(e_z^\top v_B^{\mathrm m})^2)/0.25\big)$ & $2.0$ \\
Yaw rate & $\exp\!\big(-(\tilde\omega^2+0.05\|\Pi\omega_B^{\mathrm m}\|^2)/0.5\big)$ & $1.5$ \\
Hand position & $\tfrac12\sum_s\exp(-\|\tilde\xi_s\|^2/\nu-\|\tilde\xi_s\|/\mu)$ & $2.0$ \\
\quad medium, broad & $\nu=0.005$, $0.02$; $\mu=\infty$ & $1.0$, $1.5$ \\
Hand orientation & $\tfrac12\sum_s\exp(-d_s/\nu)$; broad: $\nu=0.2$ & $1.5$, $0.25$ \\
Upright pelvis & $\exp(-\|\Pi R_P^\top e_z\|^2/0.04)$ & $1.0$ \\
Posture & $\exp\!\big(-\|\Sigma^{-1}(q-\bar q)\|^2/n\big)$ & $1.0$; arms: $0.3$ \\
Gait timing & $\tfrac12\sum_{f}(1-|c_f-s_f|)$ & $0.5$ \\
\midrule
Action rate$^\dagger$ & $\|\Delta a\|^2$, legs/waist; arms & $-0.05$, $-0.15$ \\
Joint accel.$^\dagger$ & $10^{-6}\|\ddot q\|^2$, all; additional for arms & $-0.25$, $-2.25$ \\
Ang.\ motion$^\dagger$ & $\|\Pi\,\omega_T\|^2$; $\|k_G\|^2$ & $-0.05$, $-0.025$ \\
Foot clearance$^\dagger$ & $\sum_{f}|z_f-0.1|\,\|\Pi v_f\|$ & $-1.0$ \\
Foot slip$^\dagger$ & $\sum_{f}c_f\|\Pi v_f\|^2$ & $-0.25$ \\
Soft landing$^\dagger$ & $\sum_{f}$ touchdown contact force & $-0.001$ \\
Stand still$^\dagger$ & $\|q-\bar q\|^2$, legs/waist & $-1.0$ \\
Violations & joint limits; self-contacts $>10$~N & $-10$, $-1.0$ \\
Termination & early termination & $-200$ \\
\bottomrule
\end{tabular}
\vspace{-1.5em}
\end{table}

%% file: section_VII_experiments.tex
\vspace{-0.5em}
\section{Experiments}
\label{sec:Experiments}

\vspace{-0.2em}
\subsection{Setup and Controller Synthesis}
\label{sec:Experimental_Setup}

\textit{Hardware Setup:} Two Unitree G1 humanoids, each with $27$ controlled joints and locked waist roll and pitch, face each other and carry a $2.2$~kg box of size $0.59\times0.385\times0.165$~m. One robot has dummy hands and the other has three-finger hands. Neither actively grips the payload; hook-and-loop fasteners on the hands and payload minimize slipping. Experiments are conducted in a $7\times5.36$~m indoor area with nine OptiTrack Prime~13 cameras measuring the torso, payload, and obstacle poses at $120$~Hz. Each robot carries eight markers (two on the head and six on the torso), and the payload carries seven. Pelvis and hand poses follow from forward kinematics. The NMPC and both WBCs run on a single offboard desktop computer (Intel i9-12900F, $64$~GB RAM) connected to the robots via Ethernet. Obstacles are cylinders of radius $0.125$~m. The robots are attached to two gantries, connected to each other, solely for fall protection, without weight support.

\textit{NMPC Parameters:} We use $T=0.1$~s, $N=20$ (i.e., planning over $2$~s), $Q_p^\Load=40I_3$, $q_R^\Load=10$, and $\alpha_{\terminal}=10$. We set $Q^i=\diag(5I_3,0.5I_3,5I_3,0.5I_3)$, $W^\Load=0.05I_6$, $W^i=\diag(0.2I_3,0.01I_{12})$, and $W_{\Delta u}=\diag(I_3,0.05I_{12},I_3,0.05I_{12},0.5I_6)$.

\textit{CBF Parameters and Input Limits:} We use $\beta_j=0.3$ for all CBFs and $\theta_{\max}=25^\circ$. The workspace ellipsoids use $P_s^i=\diag(0.10^{-2},0.05^{-2},0.12^{-2})$~m$^{-2}$ and are centered at $\bar\xi_{l,r}^i=\col(0.28,\pm0.13,0.10)$~m, with $\bar{\mathcal R}_s^i=I_3$. The clearance margin is $\delta=0.05$~m, $(\rho_H,\rho_T,\rho_B)=(0.05,0.17,0.25)$~m, and $a_T=\col(0,0,0.25)$~m. The payload is covered by $M=4$ ellipsoids with $(\rho_m,\rho_z)=(0.23,0.15)$~m and centers $(\pm0.125,\pm0.10,0.14)$~m. Each bar is covered by four or six spheres. The NMPC considers up to $n_{\Oset}=6$ spheres, those nearest to the formation. Pelvis inputs satisfy $|v_x^i|,|v_y^i|\leq0.3$~m/s and $|\omega_B^i|\leq0.8$~rad/s. The componentwise linear and angular velocity bounds are $0.6$~m/s and $1.5$~rad/s for pelvis-relative hand motion and $(0.3,0.3,0.5)$~m/s and $0.6$~rad/s for the payload, respectively.

\textit{Real-Time Implementation:} The NMPC is formulated in CasADi~\cite{CasADI} and solved at $10$~Hz using IPOPT~\cite{IPOPT} with the MA57 linear solver and a fixed budget of $4$ iterations, with median solve times of $61$--$64$~ms. In the trials below, $0.2$--$5.8\%$ of the solves exceeded $T$.

\vspace{-0.5em}
\subsection{Hardware Experiments}
\label{sec:Hardware_Experiments}

The experiments are grouped into payload tracking, static obstacle avoidance, and dynamic obstacle avoidance (Fig.~\ref{fig:snapshots}). Tracking errors are reported only for the first group (Table~\ref{tab:results}), since the CBFs intentionally deviate from the reference, which ignores the obstacles, in the other two.

\begin{table}[t]
\centering
\caption{Payload tracking: horizontal position error $e_p$ and orientation error $\theta$ (see \eqref{eq:payload_tracking_error}) after the first $4$~s of the $130$~s figure-eight and $240$~s rectangle trials.}
\vspace{-0.5em}
\label{tab:results}
\footnotesize
\setlength{\tabcolsep}{6pt}
\begin{tabular}{@{}lcccc@{}}
\toprule
 & Level & Banking & Pushes & Rectangle \\
\midrule
$e_p$ mean / max [cm] & $1.8$ / $4.3$ & $2.2$ / $6.0$ & $5.2$ / $31.9$ & $1.4$ / $4.1$ \\
$\theta$ max [deg] & $9.3$ & $10.0$ & $17.6$ & $6.7$ \\
\bottomrule
\end{tabular}
\vspace{-1.4em}
\end{table}

\begin{figure}[t]
\centering
\includegraphics[width=\columnwidth]{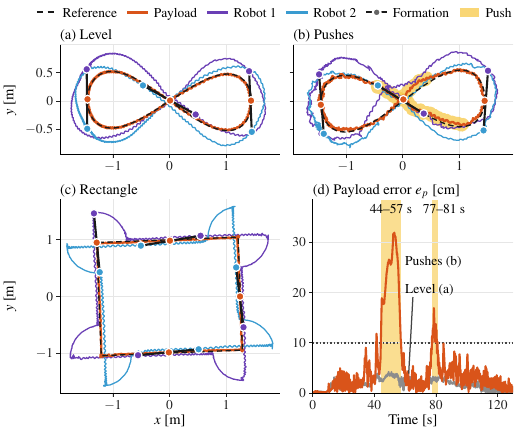}
\vspace{-2.0em}
\caption{Payload tracking. (a)--(c) Measured payload and pelvis paths in the horizontal plane with the payload reference. Connected dots show the formation at the start and at selected later times. (d) Payload position error in the trials of (a) and (b). Shading in (b) and (d) marks the two longest periods with an error above $10$~cm, caused by manual pushes.}
\label{fig:tracking}
\vspace{-1em}
\end{figure}

\begin{figure}[t]
\centering
\includegraphics[width=\columnwidth]{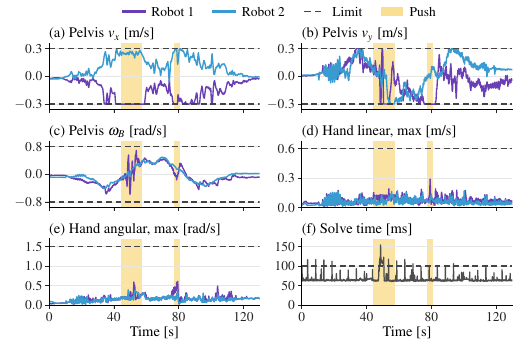}
\vspace{-2.0em}
\caption{Commanded inputs and solve time in the figure-eight trial with pushes. (a)--(c) Pelvis inputs. (d), (e) Infinity norm of the pelvis-relative linear and angular hand velocities of each humanoid. (f) NMPC solve time. Dashed lines mark the input limits and $T$. Shading is as in Fig.~\ref{fig:tracking}.}
\label{fig:inputs}
\vspace{-1.1em}
\end{figure}

\textit{Payload Tracking and Disturbance Rejection:} The humanoids track a $2.9\times1.0$~m figure eight, with and without banking (tilting the payload by up to $15^\circ$ into the turns), and a $2.0\times2.5$~m rectangle with in-place $90^\circ$ turns (Figs.~\ref{fig:snapshots}(a)--(d) and \ref{fig:tracking}). At reference speeds of up to $0.15$~m/s and without disturbances, mean horizontal errors remain below $2.5$~cm (Table~\ref{tab:results}), and height errors never exceed $2.5$~cm. Under hard manual pushes, the horizontal error reaches $31.9$~cm and then decreases from $27$~cm to below $5$~cm in about $5$~s. Fig.~\ref{fig:inputs} shows the commanded inputs and solve times in the trial with pushes. During the longest push, $v_x$ of one humanoid stays at its limit, and most of the solves exceeding $T$ occur. In all reported trials, the hand velocities remain below $0.35$~m/s and $0.9$~rad/s.

\textit{Static Obstacles:} The formation passes over, under, and around obstacles. The reference is a straight path from the initial payload pose to a manually chosen goal beyond the obstacles, without a path planner. \emph{Over:} with a reference height of $0.80$~m, the CBFs raise the payload to $0.91$~m over four vertical cylinders of equal height and to $0.93$~m over uneven ones (Fig.~\ref{fig:snapshots}(e)--(f)). \emph{Under:} with a reference height of $0.90$~m, they lower it to $0.80$~m beneath a hanging bar (Fig.~\ref{fig:snapshots}(g)). \emph{Around:} with two bars, the formation passes beneath one and around the end of the other (Fig.~\ref{fig:snapshots}(h)). It also maneuvers around two low bars and a vertical post (Fig.~\ref{fig:snapshots}(i)). Since the arms are not modeled in the CBFs, low bars are modeled with twice their actual radius to provide additional clearance. The cylinder and single-bar trials penalized $\|\epsilon(R^{\Load,\des},R^\Load)\|^2$ instead of $e_R^\Load$, and only the three-obstacle trial included the Type VI CBFs.

\textit{Dynamic Obstacle:} While the formation holds the payload, a dynamic obstacle, here a tracked person modeled as a sphere of radius $0.6$~m, repeatedly approaches it (Fig.~\ref{fig:snapshots}(j)). Over seven approaches in the first $95$~s of the trial, with closing speeds up to $0.5$~m/s, the humanoids move away from the obstacle and then return, with a maximum payload displacement of $16$~cm. Since the CBFs are formulated for static obstacles, with positions updated at each sampling instant, faster approaches would require predicting the obstacle motion.

\begin{figure}[t]
\centering
\includegraphics[width=\columnwidth]{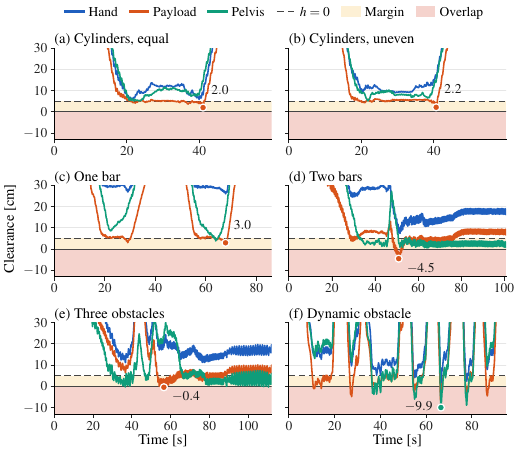}
\vspace{-2.0em}
\caption{Minimum clearance between the obstacle spheres and the modeled envelopes of the hands (Type III), payload (Type II), and pelvises (Type V). The dashed line marks the $5$~cm clearance $\delta$, i.e., $h=0$; below it, the CBF is negative. Dots mark the minimum of each trial. Values above $30$~cm are not shown.}
\label{fig:clearance}
\vspace{-1.1em}
\end{figure}

\textit{Obstacle Clearance:} No physical collision occurred in any of the reported trials, and all CBFs remain nonnegative in undisturbed tracking. In the other trials, some CBFs become negative due to imperfect tracking and the limited number of solver iterations (Fig.~\ref{fig:clearance}). However, the violations are small. With static obstacles, the hands keep the full $5$~cm clearance, while the payload and pelvises enter it by only $0.5$--$2.5$~cm on average. The modeled shapes, which are larger than the actual bodies, occasionally overlap with the obstacles, by at most $4.5$~cm in the static case and $9.9$~cm in the dynamic case, without physical contact. The hand--torso, workspace, and orientation limits are exceeded by at most $4$~cm and $4^\circ$.

\vspace{-0.5em}
\subsection{Ablation Studies and Comparisons}
\label{sec:Ablation_Studies}

\begin{figure}[t]
\centering
\includegraphics[width=\columnwidth]{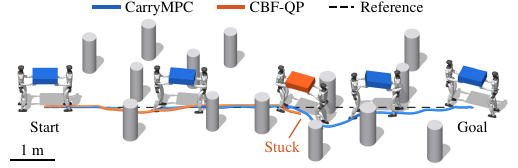}
\vspace{-2.0em}
\caption{One of the $20$ random layouts with the payload paths and the robots at selected times. CarryMPC reaches the goal, but the CBF-QP gets stuck.}
\label{fig:layout}
\vspace{-1.1em}
\end{figure}

\begin{figure}[t]
\centering
\includegraphics[width=\columnwidth]{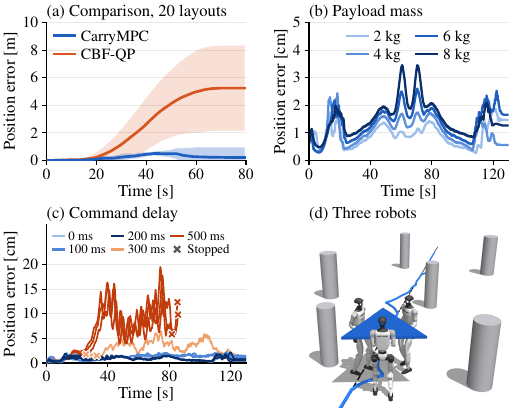}
\vspace{-2.4em}
\caption{Simulation comparison and ablation studies. (a) Payload position error (mean $\pm$ SD) over the $20$ random layouts, including failed trials. (b) Error for different payload masses, unknown to the NMPC. (c) Error for different command delays, with three simulations each. Curves in (b) and (c) are smoothed with a $2$~s moving average. (d) Three robots with an $8$~kg board.}
\vspace{-1.1em}
\label{fig:simulations}
\end{figure}

\textit{Comparison With a CBF-QP:} To evaluate the benefit of prediction, we compare CarryMPC with a CBF-QP, a common one-step safety filter that has also been used for cooperative quadrupeds~\cite{JKim_CBF_CooperativeLoco}. A proportional controller with reference feedforward computes the payload velocity, the hands move rigidly with the payload, and the pelvises keep their nominal poses relative to the hands. At each step, the QP finds the closest input satisfying the same CBFs, grasp constraints, and input bounds. In MuJoCo, both follow a straight $10$~m reference through the same $20$ random layouts, each with $14$ vertical pillars (radii of $15$--$20$~cm) at least $0.8$~m apart (Fig.~\ref{fig:layout}). For both, $\theta_{\max}=15^\circ$, turn-rate changes are limited, and the CBFs use pillar radii enlarged by $8$~cm, since the arms are not modeled. A trial succeeds if the payload stops within $15$~cm of the goal without contact or a stop by the monitors of Section~\ref{sec:NMPC_Implementation}. CarryMPC achieves a success rate of $75\%$ ($15$ of $20$ layouts), compared with $10\%$ ($2$ of $20$) for the CBF-QP. The average RMS position error of CarryMPC over all layouts is $89\%$ lower ($0.36$ vs. $3.41$~m), where the payload of a stopped trial is kept at its last position while the reference continues (Fig.~\ref{fig:simulations}(a)). In the two layouts solved by both, its error is four times lower. Without prediction, the CBF-QP gets stuck in front of pillars in nine layouts (Fig.~\ref{fig:layout}), and the monitors stop it in nine others because its lateral commands change abruptly. The five CarryMPC failures are due to arm contact (three), a wrist joint limit (one), and not reaching the goal (one).

\textit{CBF Types:} We repeat the three-obstacle experiment of Fig.~\ref{fig:snapshots}(i) in MuJoCo with one CBF type removed at a time and obstacle contacts disabled. With all types, the payload and pelvises avoid all obstacles. Without Type II or V, the payload or a pelvis penetrates an obstacle by $23$~cm or $33$~cm, respectively. Without Type IV, the hands leave their workspace, and without Type VI, the hand rotation reaches $41^\circ$ ($\theta_{\max}=25^\circ$).

\textit{Unmodeled Payload Mass:} The NMPC is kinematic and does not use the payload mass. To assess its robustness, we repeat the figure eight in closed-loop MuJoCo simulations with payloads of $2$, $4$, $6$, and $8$~kg, without changing the controller. All trials are completed, and the RMS position error increases only from $1.0$ to $1.7$~cm (Fig.~\ref{fig:simulations}(b)), since the WBC compensates for most of the additional load. At $10$~kg, a wrist motor reaches its torque limit before walking starts.

\textit{Command Delay:} In practice, the NMPC commands may reach the robots late due to computation and communication. To study this effect, we repeat the figure eight in MuJoCo with a $2$~kg payload and delay the commands by up to $500$~ms, with three simulations per delay. The robots complete the task in all simulations with delays of up to $200$~ms, and the RMS position error stays below $1.5$~cm. With a delay of $300$~ms, only one of the three simulations is completed, and with $500$~ms, none (Fig.~\ref{fig:simulations}(c)).

\textit{Extension to Three Robots:} We also simulate three G1s carrying a triangular board in MuJoCo (Fig.~\ref{fig:simulations}(d)). With $93$ states and $51$ inputs, the median solve time is $152$~ms for $N=20$, which exceeds the $100$~ms sampling period. We therefore use $N=10$, which reduces it to $42$~ms. The team carries an $8$~kg board along a $10$~m path between six pillars. In simulation, it reaches the goal within $2$~cm without contact. With a $10$~kg board, an ankle motor can reach its torque limit.

%% file: section_VIII_conclusion.tex
\vspace{-0.5em}
\section{Conclusion}
\label{sec:Conclusion}

This paper presented CarryMPC, a CBF-based NMPC framework for cooperative loco-manipulation by two humanoids carrying a shared payload with both hands. From a payload reference alone, the centralized NMPC plans the pelvis and hand motions of both robots under rigid grasp constraints and six types of CBFs, while local RL-based WBCs track the plan. In the reported experiments, two Unitree G1 humanoids tracked the payload reference with mean horizontal errors below $2.5$~cm without disturbances, recovered from strong pushes, and moved the payload over, under, and around obstacles without a path planner or physical collisions.

Over $20$ random obstacle layouts in simulation, CarryMPC achieved a $75\%$ success rate, compared with $10\%$ for a one-step CBF-QP, and reduced the average RMS payload position error by $89\%$. Simulation ablation studies showed the role of the main CBF types and robustness to unmodeled payloads of up to $8$~kg and command delays of up to $200$~ms. The formulation extends to three humanoids in simulation, but the solve time grows with the number of robots. Future work will develop distributed NMPC with CBFs for larger teams, include the arms in the CBFs, and use onboard perception to predict the motion of dynamic obstacles.

\vspace{-0.5em}
\section*{Acknowledgment}

ChatGPT and Claude were used for language editing of the authors' manuscript and refinement of the plotting code.